\pdfoutput=1
\documentclass[letterpaper]{article}
\usepackage[ccby]{aaai2027}
\usepackage[hyphens]{url}
\usepackage{graphicx}
\usepackage{natbib}
\usepackage{caption}
\usepackage{amsmath}
\usepackage{amssymb}
\usepackage{booktabs}
\usepackage{multirow}
\usepackage{makecell}

\title{Asymmetric Temporal Modulation Distillation for Streaming Multi-Frame Infrared Small Target Detection}
\author{
    Xiang Zhou,
    Ruojing Li,
    Yingqian Wang,
    Xin Zhang,
    Xinyi Ying\corresponding,
    Huaiyu Chen\corresponding,
    Jun Chen\corresponding
}
\affiliations{
    National University of Defense Technology, Changsha, China\\
    zx\_25@nudt.edu.cn, liruojing@nudt.edu.cn, wangyingqian16@nudt.edu.cn, zhangxin21@nudt.edu.cn,\\
    yingxinyi18@nudt.edu.cn, dantehy@mail.ustc.edu.cn, chenjun11@nudt.edu.cn
}

\begin{document}

\maketitle

\begin{abstract}
Multi-frame infrared small target (MIRST) detection requires both effective use of temporal evidence to distinguish dim targets from dynamic clutter and efficient frame-wise inference for practical deployment. Temporal-window methods preserve fine-grained evidence but require multi-frame buffering and redundant computation over overlapping windows, whereas streaming detectors support efficient long-horizon modeling through one-pass processing and cached states but may attenuate weak target cues through recurrent compression. To bridge this accuracy--efficiency gap, we propose Asymmetric Temporal Modulation Distillation (ATMD), which transfers temporal discrimination from Temporal Guided Spatial Mamba Network (TGSMNet), a temporal-window teacher that converts window-level temporal evidence into spatial modulation, to TGSMNet-S, a lightweight streaming student that preserves the same spatial-recalibration mechanism through recurrent state updates. Despite their different temporal mechanisms, both models expose temporally generated scale--shift coefficients that form a functionally aligned distillation interface without architecture-specific feature matching. Through this interface, ATMD imposes teacher-relative directional constraints that penalize student coefficient deficits in target regions and excesses in background regions. Across three public MIRST benchmarks, TGSMNet achieves favorable target-recovery and false-alarm trade-offs, while TGSMNet-S retains competitive detection using 73.4\% fewer parameters and 75.7\% fewer GFLOPs, with 6.9$\times$ the throughput and lower peak memory than its teacher.
\end{abstract}

\begin{links}
    \link{Code}{https://github.com/timereader1/TGSMNet-ATMD}
\end{links}

\section{Introduction}

\begin{figure}[t]
    \centering
    \includegraphics[width=1\columnwidth]{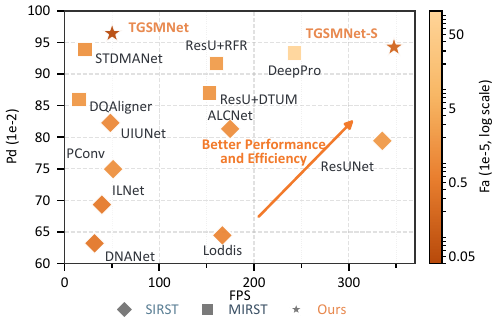}
    \caption{Detection--efficiency trade-off on IRSatVideo-LEO. The axes show FPS and $P_d$, color encodes $F_a$, and shape distinguishes method categories.}
    \label{fig:tradeoff_plot}
\end{figure}

\begin{figure}[t]
    \centering
    \includegraphics[width=1\columnwidth]{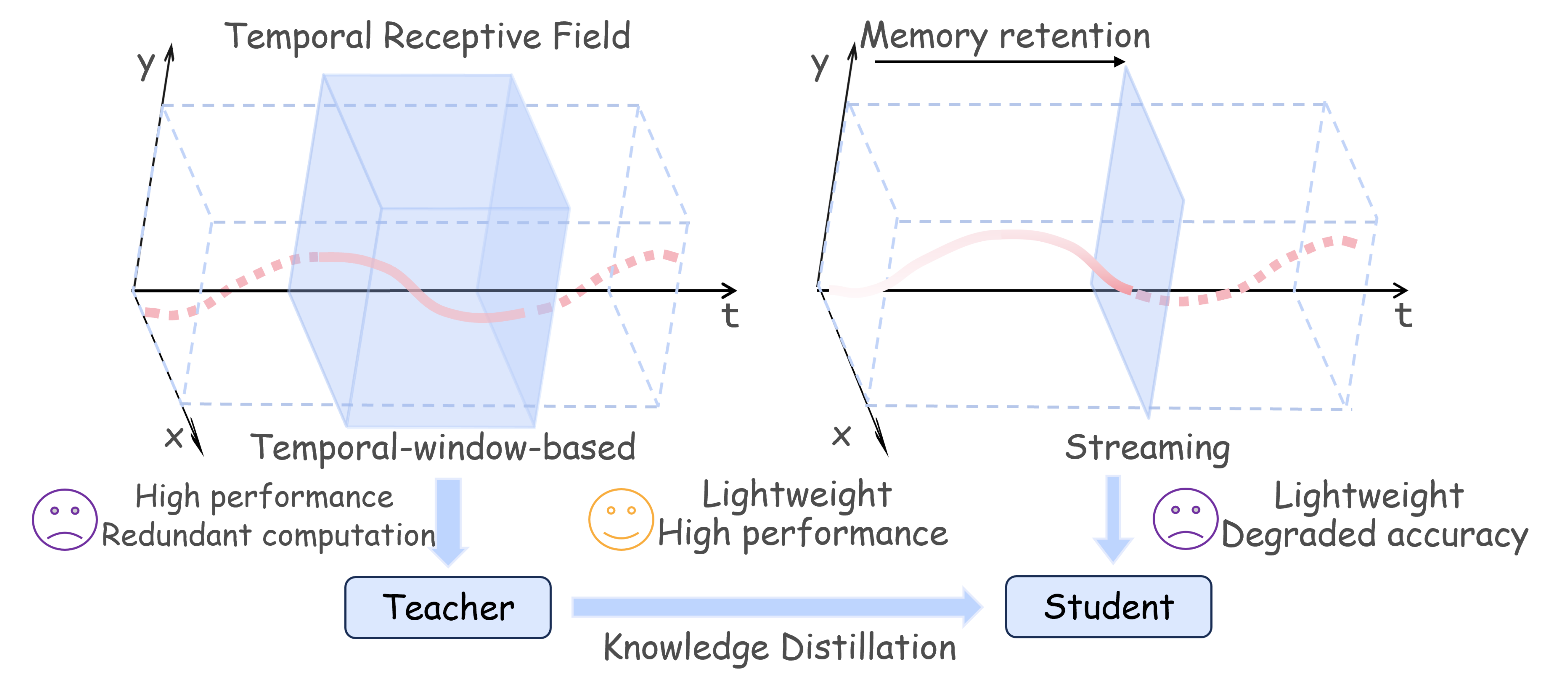}
    \caption{Temporal-window and streaming access patterns. The former jointly accesses all observations within each input window but buffers and recomputes overlapping frames, whereas the latter updates persistent states frame by frame.}
    \label{fig:intro_framework}
\end{figure}

Multi-frame infrared small target (MIRST) detection aims to localize dim and small targets in infrared sequences and underpins applications such as surveillance, early warning, and remote sensing~\cite{wang2024robust,ying2025irsatvideo}. Because targets typically occupy only a few pixels and exhibit weak contrast~\cite{gao2013infrared,chen2014local}, consecutive frames provide essential temporal evidence for confirming target persistence and rejecting sensor noise, dynamic backgrounds, and structured clutter~\cite{li2025dtum,ying2025irsatvideo,li2026deeppro}. Existing MIRST detectors mainly access this evidence through two paradigms. \emph{Temporal-window methods} jointly process consecutive frames and preserve fine-grained evidence from all observations within each input window~\cite{yan2023stdmanet,li2025dtum,huang2024lmaformer,li2026deeppro}, but their information coverage is bounded by the window length; moreover, overlapping-window inference repeatedly processes shared frames and requires multiple frames to be buffered, increasing computation and peak inference memory. In contrast, \emph{streaming} methods process each arriving frame once using the current observation and cached historical states~\cite{ying2025irsatvideo}, enabling efficient modeling of much longer causal histories, but recurrent compression may attenuate weak target cues. Figure~\ref{fig:tradeoff_plot} summarizes this detection--efficiency trade-off, while Figure~\ref{fig:intro_framework} contrasts the two temporal access patterns. The core challenge is therefore to combine the fine-grained temporal evidence available to window-level modeling with efficient long-horizon streaming inference.

Knowledge distillation~\cite{hinton2015distilling} offers a natural bridge between these paradigms: a temporal-window teacher can guide a lightweight streaming student during training and be removed at inference. However, effective distillation across their different temporal mechanisms requires two ordered design decisions. First, \emph{what should be transferred}? The teacher retains frame-resolved evidence across the full observation window, whereas the student compresses causal history into recurrent states; consequently, their internal features may not share the same temporal semantics even when spatially aligned. A viable distillation interface must therefore expose a quantity with the same functional meaning under both temporal mechanisms. Second, \emph{how should it be transferred}? Target recovery and clutter suppression require opposite corrections: insufficient target evidence should be strengthened, whereas excessive background responses should be restrained. The transfer objective must therefore account for this task asymmetry rather than indiscriminately enforcing teacher--student equality.

To obtain a functionally aligned transfer target, we instantiate Asymmetric Temporal Modulation Distillation (ATMD) with a paired temporal-window teacher and streaming student. Temporal Guided Spatial Mamba Network (TGSMNet) serves as the teacher, jointly aggregating the observations within each input window and converting fine-grained temporal evidence into scale--shift coefficients for spatial modulation. Its lightweight counterpart, TGSMNet-Streaming (TGSMNet-S), replaces temporal-window access with recurrent state updates while preserving the same spatial-recalibration mechanism. Although the two models encode temporal evidence differently, their temporally generated scale--shift coefficients perform the same spatial-recalibration function at corresponding stages. These coefficients therefore form a functionally aligned distillation interface, specifying what can be transferred without directly matching architecture-specific features.

Functional alignment makes these coefficients transferable, but symmetric matching would ignore the opposite correction needs of targets and background. ATMD thus imposes teacher-relative directional constraints: student coefficient deficits are penalized in target regions, whereas excesses are penalized in background regions; deviations in the opposite directions are left unconstrained. A prediction-level constraint further suppresses student background probabilities that exceed the teacher's. During training, the aligned intermediate coefficients and output predictions provide these two levels of supervision; after training, the teacher and all distillation branches are discarded. TGSMNet-S then processes each arriving frame once with persistent states, avoiding multi-frame buffering and overlapping-window recomputation.

Our main contributions are summarized as follows:
\begin{itemize}
    \item We propose ATMD, a novel distillation framework that, for the first time, transfers temporal discrimination from a window-based teacher (i.e., TGSMNet) to a streaming student (i.e., TGSMNet-S). This framework strategically harnesses the teacher's fine-grained evidence and the student's efficient streaming inference, bridging the two paradigms without requiring identical internal features.
    \item The core of ATMD lies in directionally distilling functionally aligned scale--shift coefficients, which serve the same spatial recalibration role in both models. Specifically, it penalizes student coefficient deficits in target regions and excesses in background regions relative to the teacher, transferring temporal discrimination without directly matching architecture-specific features.    
    \item Across three public MIRST benchmarks, TGSMNet achieves favorable target-recovery/false-alarm trade-offs, while TGSMNet-S retains competitive detection with 0.27M parameters, 0.73 GFLOPs, and 347.85 FPS.
\end{itemize}

\begin{figure*}[t]
    \centering
    \includegraphics[width=1\textwidth]{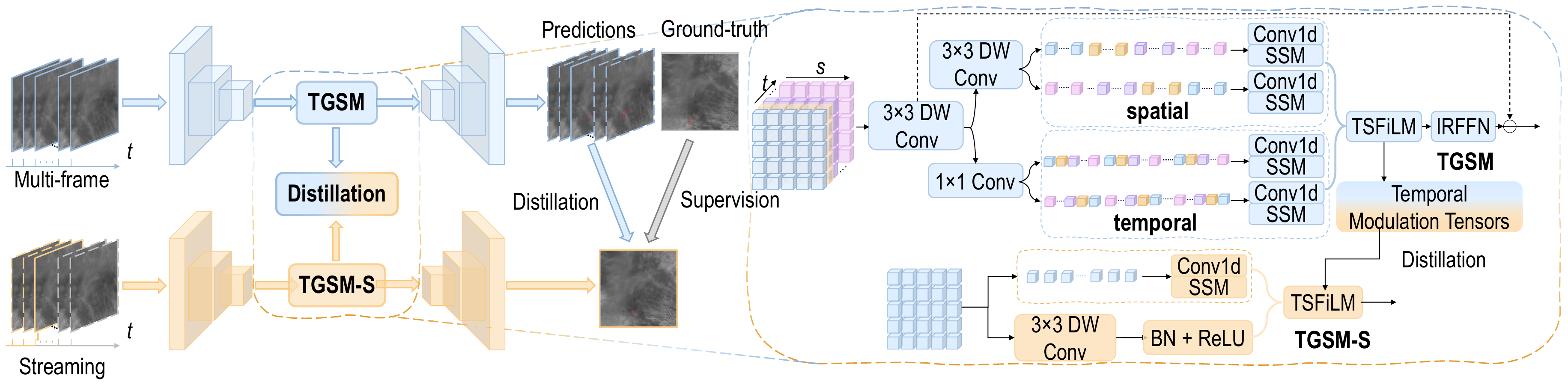}
    \caption{Framework overview. Left: the temporal-window teacher and streaming student receive ground-truth and ATMD supervision; right: TGSM and TGSM-S expose matched modulation interfaces through window and recurrent temporal modeling.}
    \label{fig:framework}
\end{figure*}

\section{Related Work}

Infrared small target detection (IRSTD) has been extensively studied under both single-frame (SIRST) and multi-frame (MIRST) settings. SIRST detectors exploit local contrast, nested attention, or domain-auxiliary priors~\cite{gao2013infrared,chen2014local,dai2021attentional,li2022dense,yang2025pinwheel,chen2026domain}, but degrade when single-frame signal-to-clutter ratio is low. MIRST detectors incorporate multi-frame evidence via either temporal-window modeling~\cite{yan2023stdmanet,li2025dtum,li2023srstt,luo2024fourdstbtmd,huang2024lmaformer,chen2024sstnet,chen2025mopkl,li2026deeppro} or recurrent streaming~\cite{ying2025irsatvideo}. Window-based detectors retain fine-grained inter-frame cues but incur frame buffering and overlapping-window recomputation, whereas streaming detectors operate frame by frame with cached states but risk attenuating weak targets under recurrent compression. Rather than developing these two MIRST paradigms separately, we bridge their temporal-access asymmetry by using a temporal-window teacher to supervise a lightweight streaming student.

Structured state-space models (SSMs) provide a natural basis for this pairing. S4 and Mamba support efficient long-range and selective sequence modeling~\cite{gu2022s4,gu2024mamba}, with subsequent extensions to visual and video tasks~\cite{zhu2024visionmamba,li2024videomamba,yang2024vivim}. Their finite-sequence and recurrent forms can instantiate the teacher and student within a related modeling family. However, architectural relatedness does not ensure representation-level correspondence because window-based features and causal recurrent states encode temporal evidence in different forms. We therefore connect the two models through a shared modulation interface rather than directly matching their internal features.

Knowledge distillation commonly transfers predictions, intermediate features, or one-sided activation boundaries~\cite{hinton2015distilling,romero2014fitnets,heo2019ab,yang2024vitkd,wang2019fgfi,guo2021defeat}. For dense prediction, CWD aligns channel-wise spatial distributions, MGD reconstructs masked features, and HeteroAKD addresses architectural heterogeneity via feature-to-logit projection~\cite{shu2021channel,yang2022mgd,huang2025heteroakd}. Existing temporal KD methods maintain identical or offline temporal access~\cite{bajestani2020tkd,jiang2024v2idetr}, rather than addressing temporal-access asymmetry from a non-causal window teacher to a strictly causal streaming student. ATMD specifically targets this window-to-streaming setting by imposing teacher-relative directional constraints on functionally aligned modulation coefficients and background predictions, transferring temporal recalibration without enforcing equality between architecture-specific features.
\section{Methodology}

\subsection{Framework Overview}

Figure~\ref{fig:framework} summarizes the two-stage training procedure and the streaming inference path. TGSMNet is first trained with ground-truth supervision and then frozen. During student training, the upper path processes a temporal window with the TGSMNet teacher, whereas the lower path processes the same sequence frame by frame with TGSMNet-S. At the S4 (one-quarter-resolution) and S8 (one-eighth-resolution) stages, TGSM and TGSM-S expose corresponding scale--shift coefficients, and both models also produce output predictions. Ground truth provides the supervised objective and the foreground/background masks. ATMD applies teacher-relative directional guidance to the aligned coefficients and suppresses residual background over-activation at the prediction level. The right panel contrasts the corresponding modules: TGSM derives modulation through joint temporal-window aggregation, whereas TGSM-S derives it from recurrent state updates. After training, the teacher and all distillation components are discarded. TGSMNet-S alone processes each arriving frame while maintaining persistent states. The following subsections describe the temporal-window teacher, the streaming student, and the ATMD objective in turn.

\begin{table*}[t]
\centering
\begingroup
\small
\setlength{\tabcolsep}{1mm}
\begin{tabular}{c l ccc ccc ccc c c c}
\toprule
& \multicolumn{1}{c}{\multirow{2}{*}{Methods}} &
\multicolumn{3}{c}{IRSatVideo-LEO} &
\multicolumn{3}{c}{NUDT-MIRSDT-HiNo} &
\multicolumn{3}{c}{TSIRMT} &
\multirow{2}{*}{\makecell[c]{\#Params\\(M)$\downarrow$}} &
\multirow{2}{*}{GFLOPs$\downarrow$} &
\multirow{2}{*}{FPS$\uparrow$} \\
\cmidrule(lr){3-5} \cmidrule(lr){6-8} \cmidrule(lr){9-11}
&  & $P_d\uparrow$ & $F_a\downarrow$ & AUC $\uparrow$ & $P_d\uparrow$ & $F_a\downarrow$ & AUC $\uparrow$ & $P_d\uparrow$ & $F_a\downarrow$ & AUC $\uparrow$ &  &  &  \\
\midrule
\multirow{9}{*}{\rotatebox{90}{\emph{SIRST Detection}}}
& ResUNet (ITME'18) & 79.42    & 1.85    & 87.62    & 35.51 & 22.55 & 93.91 & 60.51    & 397.44      & 89.53    & 3.656   & 1.30   & \underline{335.46} \\
& ALCNet (TGRS'21)  & 81.33    & 1.24    & 92.63    & 36.09 & 91.99 & 93.26 & 37.13    & 264.95      & 69.21    & 3.457   & \textbf{0.45} & 174.80 \\
& UIUNet (TIP'22)   & 82.27    & 0.92    & 99.08    & 43.67 & 28.87 & 92.46 & 84.06    & 141.79      & 98.16    & 202.152 & 54.50 & 48.32 \\
& DNANet (TIP'22)   & 63.20 & 0.40  & 79.69 & 49.16 & 60.98 & 93.73 & 78.34 & 97.20   & 93.11 & 18.787  & 14.28  & 31.66 \\
& MSHNet (CVPR'24)   & 74.61 & 1.35  & 90.38 & 21.81 & 44.92 & 67.48 & 33.75 & 130.30 & 75.82 & 16.262 & 6.11 & 72.05 \\
& PConv (AAAI'25)   & 74.96 & 1.26  & 87.84 & 31.00 & 23.92 & 70.50 & 61.95 & 99.88 & 80.76 & 13.651 & 10.84 & 51.24 \\
& L2SKNet (TGRS'25)   & 83.76 & 1.88  & 93.44 & 24.87 & 9.81 & 83.23 & 32.05 & 96.72 & 59.45 & 0.899 & 6.90 & 138.07 \\
& ILNet (TAES'25)   & 69.33 & 0.44  & 98.99 & 34.11 & 56.53 & 65.51 & 66.37 & \textbf{0.35} & 98.65 & 6.322 & 20.97 & 39.37 \\
& Loddis (AAAI'26)  & 64.46 & 0.77  & 95.62 & 23.19 & 16.41 & 69.56 & 63.93 & 226.41   & 94.31 & 31.141   & 8.16  & 166.69 \\
\midrule
\multirow{8}{*}{\rotatebox{90}{\emph{MIRST Detection}}}
& STDMANet (TGRS'23)           & 93.92 & 1.38  & 99.07 & 51.65 & 1.95  & 87.66 & 45.45    & 692.20       & 89.72    & 47.518 & 95.54 & 21.54 \\
& LMAFormer (TGRS'24)     & 86.36 & 1.03  & 93.61 & 32.33 & 12.89  & 63.13 & 39.14 & 283.75   & 71.18 & 410.655  & 40.99  & 14.95 \\
& ResU+DTUM (TNNLS'25)     & 87.00 & 1.59  & 95.79 & 43.90 & 4.86  & 94.13 & \textbf{94.04}    & 1297.02       & 97.13    & 1.193  & 6.28  & 152.93 \\
& ResU+RFR (TGRS'25)       & 91.70 & 2.07  & 97.55 & 55.64 & 111.23& 86.55 & 77.94 & 139.35   & 93.67 & 4.096   & 9.43  & 160.28 \\
& DQAligner (TGRS'26)          & 85.94 & 1.73  & \underline{99.16} & 33.41    & 2.95    & 80.22    & 70.85    & 143.02       & 97.36    & 2.410 & 27.56 & 15.30 \\
& DeepPro (TPAMI'26)           & 93.32    & 104.27    & \textbf{99.45}    & 58.82 & \underline{1.66}  & \textbf{96.38} & 75.05 & 418.21   & 94.13 & \textbf{0.197} & 1.01 & 242.68 \\
& TGSMNet (ours)               & \textbf{96.43} & \textbf{0.04}  & 98.52 & \textbf{64.34} & \textbf{1.09}  & \underline{95.49} & \underline{91.37} & \underline{34.25}  & \textbf{98.94} & 1.001 & 3.00 & 50.21 \\
& TGSMNet-S (ours)             & \underline{94.25} & \underline{0.16}  & 98.68 & \underline{63.04} & 1.75  & 95.07 & 86.95 & 46.52  & \underline{98.84} & \underline{0.266} & \underline{0.73} & \textbf{347.85} \\
\bottomrule
\end{tabular}
\endgroup
\caption{Comparison on three benchmarks. $P_d$/AUC and $F_a$ are reported in units of $10^{-2}$ and $10^{-5}$, respectively; parameters are in millions, and GFLOPs/FPS are measured per output frame at $256\times256$ under the same hardware. Bold and underline indicate the best and second-best values.}
\label{tab:sota_results}
\end{table*}

\subsection{TGSMNet: Temporal-Window Teacher}

TGSMNet is the temporal-window teacher, converting window-level temporal evidence into spatially aligned recalibration. At S4/S8, each feature enters temporal and spatial branches. We implement the temporal branch with a bidirectional temporal Mamba to aggregate the observations at each spatial location within the input window, while the spatial branch models within-frame responses with a spatial Mamba. The temporal output produces temporally conditioned spatial FiLM~\cite{film} (TSFiLM) scale--shift coefficients $(\boldsymbol{\alpha},\boldsymbol{\beta})$, whereas the spatial output provides the response tensor $\mathbf{S}$. We then apply the affine recalibration operator
\begin{equation}
\label{eq:tsfilm}
\mathcal{R}(\mathbf{S};\boldsymbol{\alpha},\boldsymbol{\beta})
=
\mathbf{S}\odot
\big(1+\tanh(\boldsymbol{\alpha})\big)
+
\boldsymbol{\beta}.
\end{equation}
Here $\odot$ denotes element-wise multiplication. The scale factor is bounded in $(0,2)$ and equals one when $\boldsymbol{\alpha}=0$, providing an identity-centered path without sign reversal or unbounded amplification. This separation lets the temporal branch determine where and how strongly to recalibrate, while the spatial branch preserves the local response structure. Concatenation or addition would mix these two roles directly, whereas TSFiLM exposes temporal evidence as an explicit spatial recalibration signal. An inverted-residual convolutional feed-forward network (IRFFN) then performs local refinement before the output projection.

\subsection{TGSMNet-S: Streaming Student}

TGSMNet-S is the streaming student that retains the teacher's spatial recalibration interface while replacing temporal-window access with recurrent state updates. Within each TGSMNet-S stage, the TGSM-S module processes the current-frame feature at each spatial location with a recurrent Mamba update, applying a fixed state decay factor $d=0.98$ across all benchmarks. The recurrent state is updated as each frame arrives, and its output is projected to frame-specific scale--shift coefficients $(\boldsymbol{\alpha},\boldsymbol{\beta})$. A lightweight depthwise spatial path with ReLU6 activations is then recalibrated by the same operator in Eq.~\eqref{eq:tsfilm}. The modulated S4 feature is passed to the S8 encoder, and the decoder successively fuses the modulated S8 response with S4, S2, and full-resolution encoder features. Therefore, TGSMNet-S exposes S4/S8 coefficient tensors with the same functional role as the teacher while avoiding overlapping-window inference and spatial sequence modeling at deployment.

\begin{figure*}[t]
    \centering
    \includegraphics[width=1\textwidth]{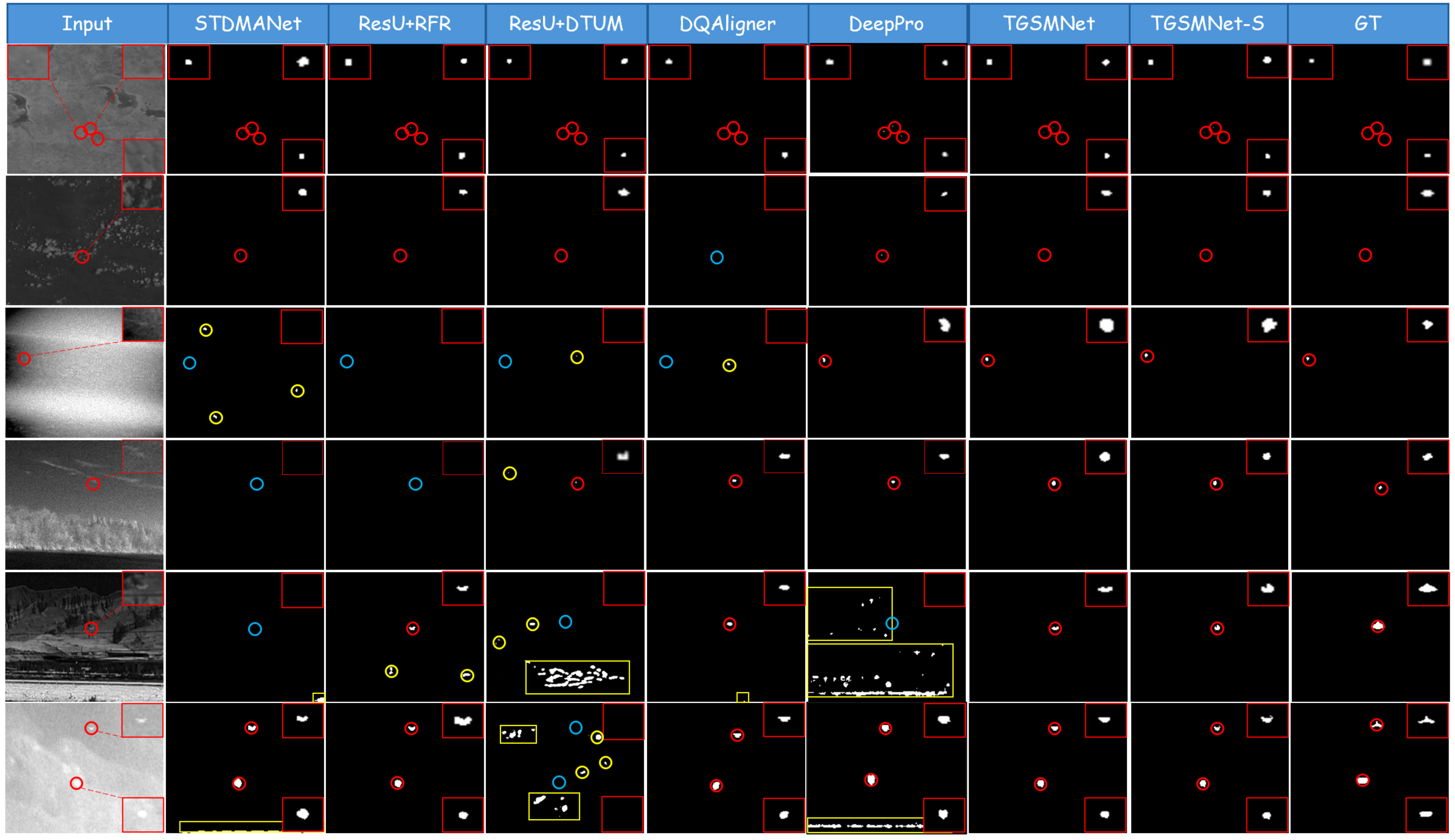}
    \caption{Qualitative comparison on IRSatVideo-LEO, NUDT-MIRSDT-HiNo, and TSIRMT. Each output includes a target zoom; red circles mark targets, while blue and yellow circles mark missed targets and false alarms, respectively.}
    \label{fig:qualitative_results}
\end{figure*}

\subsection{Asymmetric Temporal Modulation Distillation}

TGSMNet and TGSMNet-S access temporal evidence through different mechanisms: the teacher jointly aggregates an input window, whereas the student updates recurrent states frame by frame. Because their internal features and spatial responses differ, ATMD does not assume identical features or channel-wise semantic equivalence. Instead, both models expose scale--shift coefficients parameterizing the same affine recalibration~\cite{film} at aligned stages, so teacher coefficients act as training-time hints~\cite{romero2014fitnets} that induce functional alignment and regularize student recalibration. The objective also reflects the task's directional asymmetry: on target regions it penalizes student coefficient deficits below the teacher's values, whereas on background regions it penalizes student excesses above the teacher's values, complemented by background-only prediction suppression.

At each distillation stage $k\in\{4,8\}$, where $k$ indexes S4 and S8, the teacher and student expose scale--shift coefficient tensors $\mathbf{Q}_{t}^{(k)}$ and $\mathbf{Q}_{s}^{(k)}$, respectively. For model $m\in\{t,s\}$, $\mathbf{Q}_{m}^{(k)}=[\boldsymbol{\alpha}_{m}^{(k)};\boldsymbol{\beta}_{m}^{(k)}]$, where $t$ and $s$ denote the teacher and student and $[\cdot;\cdot]$ denotes channel-wise concatenation. The corresponding stages have matching channel dimensions, so the coefficients are compared directly. Let $\mathbf{M}_{\mathrm{fg}}^{(k)}$ denote the resized and channel-broadcast ground-truth target mask, define $\mathbf{M}_{\mathrm{bg}}^{(k)}=1-\mathbf{M}_{\mathrm{fg}}^{(k)}$ as the corresponding background mask, and let $N_k$ denote the number of elements in the stage-$k$ coefficient tensor. ATMD then applies separate foreground and background constraints:
\begin{equation}
\label{eq:atmd_mod_fg}
\mathcal{L}_{\mathrm{mod}}^{\mathrm{fg}}
=
\sum_{k\in\{4,8\}}\frac{1}{N_k}
\left\|
\mathbf{M}_{\mathrm{fg}}^{(k)}
\odot[\mathbf{Q}_{t}^{(k)}-\mathbf{Q}_{s}^{(k)}]_+
\right\|_2^2.
\end{equation}
\begin{equation}
\label{eq:atmd_mod_bg}
\mathcal{L}_{\mathrm{mod}}^{\mathrm{bg}}
=
\sum_{k\in\{4,8\}}\frac{1}{N_k}
\left\|
\mathbf{M}_{\mathrm{bg}}^{(k)}
\odot[\mathbf{Q}_{s}^{(k)}-\mathbf{Q}_{t}^{(k)}]_+
\right\|_2^2.
\end{equation}
Here $[x]_+=\max(x,0)$ is applied element-wise, and $\|\cdot\|_2^2$ denotes the squared Frobenius norm over the corresponding tensor. Equations~\eqref{eq:atmd_mod_fg} and~\eqref{eq:atmd_mod_bg} penalize only student coefficient deficits on foreground and excesses on background, echoing one-sided activation distillation~\cite{heo2019ab}. Although $\boldsymbol{\alpha}$ adjusts multiplicative gain while $\boldsymbol{\beta}$ adds an offset, the student's ReLU6 spatial path ensures $\mathbf{S}_s\ge 0$, so for fixed $\mathbf{S}_s$ both induce the same local sign of change: $\partial\mathcal{R}/\partial\boldsymbol{\alpha}=\mathbf{S}_s\operatorname{sech}^2(\boldsymbol{\alpha})\ge 0$ and $\partial\mathcal{R}/\partial\boldsymbol{\beta}=1>0$. Consequently, foreground lower bounds primarily safeguard target contrast ($\boldsymbol{\alpha}$), whereas background upper bounds restrain clutter offsets ($\boldsymbol{\beta}$). With fixed weights $\lambda_{\mathrm{fg}}$ and $\lambda_{\mathrm{bg}}$, we write $\mathcal{L}_{\mathrm{mod}}=\lambda_{\mathrm{fg}}\mathcal{L}_{\mathrm{mod}}^{\mathrm{fg}}+\lambda_{\mathrm{bg}}\mathcal{L}_{\mathrm{mod}}^{\mathrm{bg}}$. These losses act as one-sided regularizers on pre-recalibration coefficients rather than imposing a hard guarantee on final responses, which also depend on $\mathbf{S}$ in Eq.~\eqref{eq:tsfilm}. Masks are resized to each stage, and normalization by $N_k$ keeps the loss scale comparable across resolutions.

ATMD also suppresses residual clutter at the prediction level. Let $\mathbf{P}_s$ and $\mathbf{P}_t$ be the student and teacher probability maps after sigmoid activation, $\mathbf{M}_{\mathrm{bg}}$ the full-resolution background mask, and $N$ the number of prediction elements. We use a background-only constraint
\begin{equation}
\label{eq:atmd_pred}
\mathcal{L}_{\mathrm{pred}}
=
\frac{1}{N}
\left\|
\mathbf{M}_{\mathrm{bg}}
\odot[\mathbf{P}_s-\mathbf{P}_t]_+
\right\|_2^2.
\end{equation}
Thus, prediction-level foreground correction is disabled, while foreground guidance remains active in the modulation-level loss.

The optimization is conducted in two stages. We first train TGSMNet using ground-truth supervision only, then freeze it and train TGSMNet-S under the joint supervision of ground truth and ATMD. The teacher and the student use the same supervised objective on their respective predictions: $\mathcal{L}_{\mathrm{teacher}}=\mathcal{L}_{\mathrm{student}}^{\mathrm{GT}}=\mathcal{L}_{\mathrm{dice}}+\mathcal{L}_{\mathrm{focal}}$, where $\mathcal{L}_{\mathrm{dice}}$ and $\mathcal{L}_{\mathrm{focal}}$ denote the Dice and focal terms. The student's complete objective is
\begin{equation}
\mathcal{L}_{\mathrm{student}}
=
\mathcal{L}_{\mathrm{student}}^{\mathrm{GT}}
+\mathcal{L}_{\mathrm{mod}}
+\lambda_{\mathrm{pred}}\mathcal{L}_{\mathrm{pred}},
\end{equation}
where $\lambda_{\mathrm{fg}}=500$, $\lambda_{\mathrm{bg}}=10$, and $\lambda_{\mathrm{pred}}=2$ weight the foreground modulation, background modulation, and prediction-level distillation losses, respectively.

\section{Experiments}

\subsection{Experimental Setup}

We evaluate on IRSatVideo-LEO~\cite{ying2025irsatvideo}, NUDT-MIRSDT-HiNo~\cite{li2026deeppro}, and TSIRMT~\cite{huang2024lmaformer} using their official splits. Training uses 24-frame clips, with $256\times256$ crops for the first two datasets and $128\times128$ crops for TSIRMT, whose original frames are $200\times150$. The teacher is trained for 40 epochs and then frozen; the student is trained for 120 epochs with ATMD. Both use AdamW with a batch size of 6 and cosine-annealed learning rates initialized at $5\times10^{-4}$ and $3\times10^{-4}$, respectively, on an NVIDIA GeForce RTX 3090 Ti GPU. Following~\cite{li2025dtum,li2026deeppro}, we report target-level probability of detection ($P_d$), false alarms per image pixel ($F_a$) at threshold $0.5$ on full-resolution frames (padded to multiples of 32 for the first two benchmarks and 8 for TSIRMT), and AUC over the threshold-swept $P_d$--$F_a$ curve. Parameters, GFLOPs, and FPS measure deployment cost following DeepPro's protocol~\cite{li2026deeppro} at $256\times256$ on the same workstation.

\subsection{Comparison with State-of-the-Art Methods}

We compare nine single-frame infrared small target (SIRST) detectors---ResUNet, ALCNet, UIUNet, DNANet, MSHNet, PConv, L2SKNet, ILNet, and Loddis~\cite{xiao2018weighted,dai2021attentional,wu2022uiu,li2022dense,liu2024infrared,yang2025pinwheel,wu2025saliency,li2025ilnet,chen2026domain}---and six MIRST detectors---STDMANet, LMAFormer, ResU+DTUM, ResU+RFR, DQAligner, and DeepPro~\cite{yan2023stdmanet,huang2024lmaformer,li2025dtum,ying2025irsatvideo,deng2026learning,li2026deeppro}.

Table~\ref{tab:sota_results} reports the quantitative comparison across all three benchmarks. At the default threshold, TGSMNet leads in both $P_d$ and $F_a$ on IRSatVideo-LEO and NUDT-MIRSDT-HiNo and attains the highest TSIRMT AUC. DeepPro leads IRSatVideo-LEO AUC and ResU+DTUM leads TSIRMT $P_d$, but both have substantially higher $F_a$. TGSMNet instead provides operating-point balance rather than uniform dominance, which matters for online alerting because high recall with many clutter responses is difficult to use.

TGSMNet-S remains close to the teacher on the first two benchmarks, with $P_d$ gaps of 2.18 and 1.30 points; its AUC remains within 0.42 points of the teacher on all three benchmarks. On TSIRMT, the student trails the teacher by 4.42 $P_d$ points and 0.10 AUC points, although its $F_a$ is $12.27\times10^{-5}$ higher. It nevertheless achieves the second-highest AUC overall and the second-lowest $F_a$ among MIRST methods, indicating that the streaming student preserves most of the teacher's threshold-swept discrimination with a moderate default-operating-point cost. Figure~\ref{fig:qualitative_results} contextualizes the larger TSIRMT gap: stronger image noise and less precise annotations make weak targets more ambiguous. The teacher produces compact activations with fewer clutter detections, a pattern the student largely retains but less reliably on TSIRMT. The figure is diagnostic; Table~\ref{tab:sota_results} provides the cross-dataset evidence.

We additionally evaluate two recent MIRST detectors, SSTNet~\cite{chen2024sstnet} and MoPKL~\cite{chen2025mopkl}, under the same protocol on IRSatVideo-LEO, NUDT-MIRSDT-HiNo, and TSIRMT. Their threshold-swept AUCs are 75.45/90.40/97.62 for SSTNet and 32.90/80.97/38.34 for MoPKL, compared with 98.68/95.07/98.84 for TGSMNet-S. Because default-threshold ($0.5$) predictions were empty on several splits, their operating-point checks required lower thresholds ($0.001$ for SSTNet on IRSatVideo-LEO; $0.01$ for MoPKL on IRSatVideo-LEO and NUDT-MIRSDT-HiNo), still yielding lower $P_d$ and higher $F_a$ than TGSMNet-S across all three benchmarks.
\subsection{Efficiency Analysis}

\begin{figure}[t]
    \centering
    \includegraphics[width=1\columnwidth]{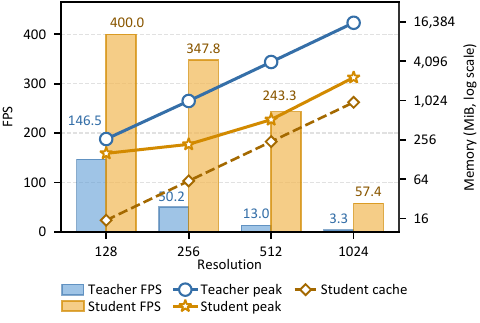}
    \caption{Throughput and memory versus input resolution. Bars show FPS; curves show TGSMNet's 24-frame peak, TGSMNet-S's streaming peak, and its persistent cache (right axis, log scale).}
    \label{fig:efficiency_scalability}
\end{figure}

\begin{table}[t]
\centering
\begingroup
\small
\begin{tabular}{clccc}
\toprule
Category & Variant & $P_d\uparrow$ & $F_a\downarrow$ & AUC$\uparrow$ \\
\midrule
\multirow{4}{*}{Components}
& w/o TGSM & 80.01 & 2.14 & 90.72 \\
& Temporal only & \underline{95.47} & 2.69 & \textbf{99.31} \\
& Spatial only & 81.50 & 4.28 & 98.28 \\
& w/o IRFFN & 91.03 & 0.21 & 95.27 \\
\midrule
\multirow{3}{*}{Fusion}
& Concat fusion & 90.84 & 1.30 & 96.38 \\
& Add fusion & 94.15 & \underline{0.15} & 98.29 \\
& Standard FiLM & 92.94 & \underline{0.15} & 96.78 \\
\midrule
& TGSMNet & \textbf{96.43} & \textbf{0.04} & \underline{98.52} \\
\bottomrule
\end{tabular}
\endgroup
\caption{Ablations of the TGSM components and fusion strategies.}
\label{tab:tgsm_arch_ablation}
\end{table}

TGSMNet-S uses 26.6\% of TGSMNet's parameters and 24.3\% of its GFLOPs and runs 6.9$\times$ faster at $256\times256$ (Table~\ref{tab:sota_results}). Across resolutions from $128\times128$ to $1024\times1024$, Figure~\ref{fig:efficiency_scalability} shows higher student throughput and lower peak allocation than the 24-frame teacher; its separate cache spans each scene and is reset at scene boundaries, so the teacher's window does not cap the student's full-scene causal history.

Against recurrent ResU+RFR, TGSMNet-S uses 93.5\% fewer parameters and 92.3\% fewer GFLOPs, runs 2.17$\times$ faster, and improves all three metrics on every dataset. DeepPro has fewer parameters (0.197M versus 0.266M), but the student uses 27.7\% fewer GFLOPs and runs 43.3\% faster, with higher $P_d$ on all benchmarks and substantially lower $F_a$ on IRSatVideo-LEO and TSIRMT; DeepPro retains higher AUC on IRSatVideo-LEO and NUDT-MIRSDT-HiNo, whereas TGSMNet-S leads by 4.71 points on TSIRMT. Thus, TGSMNet-S is a high-throughput, low-compute Pareto point without dominating every axis.

\begin{figure}[t]
    \centering
    \includegraphics[width=1\columnwidth]{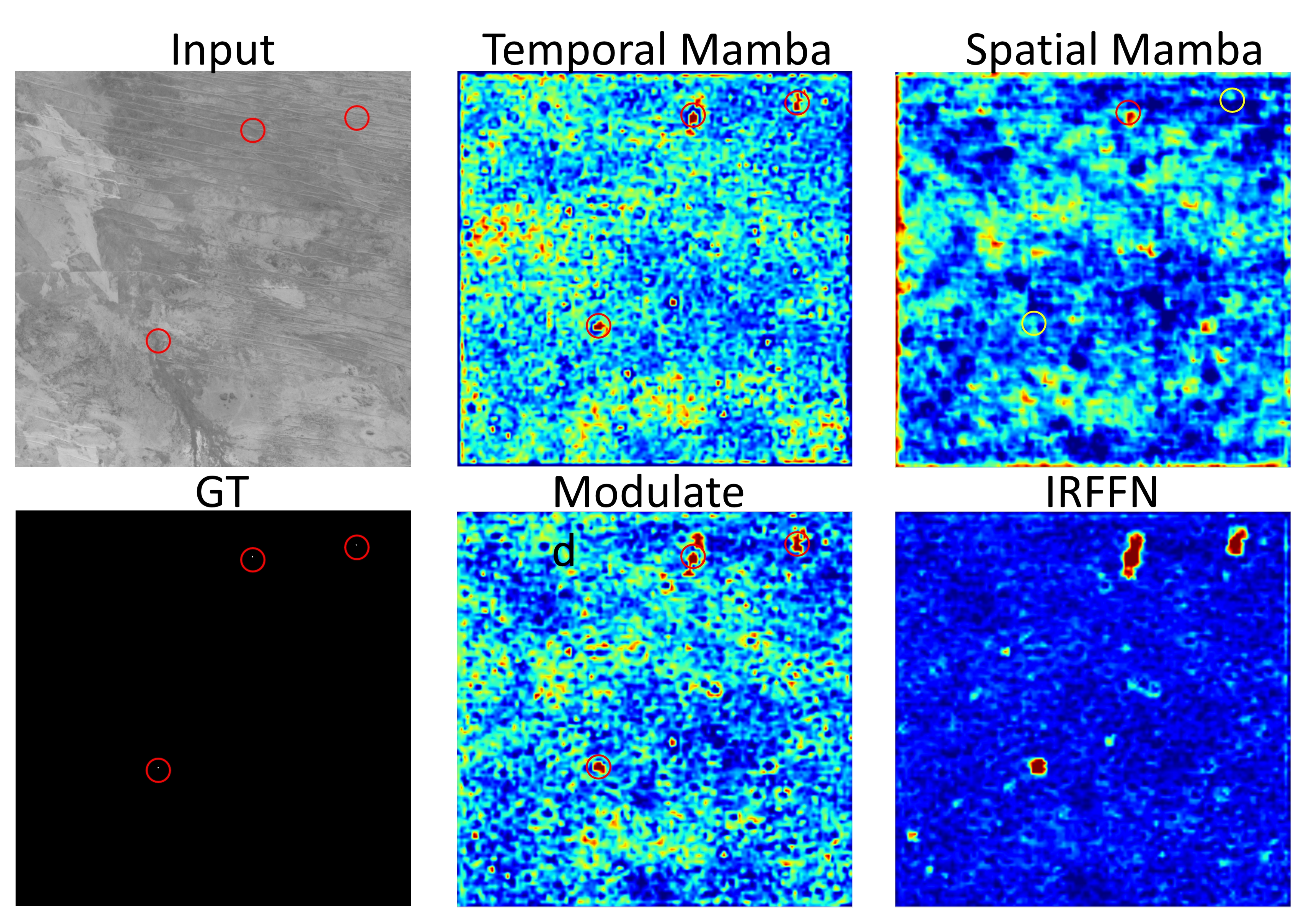}
    \caption{Internal TGSM responses for one example. Input and GT serve as references; circles mark target locations, and warmer colors indicate larger response magnitudes.}
    \label{fig:internal_response}
\end{figure}

\subsection{Ablation Studies}

Primary ablations on IRSatVideo-LEO test TGSM response formation, the transferred signal and direction, and supervision location and prediction-level terms, followed by cross-benchmark, multi-seed, and cross-dataset robustness checks.

Table~\ref{tab:tgsm_arch_ablation} isolates the teacher architecture. Bidirectional temporal Mamba aggregates weak target cues across the full window while averaging transient clutter, yet temporal-only modeling incurs $F_a=2.69$ ($67\times$ TGSMNet's $0.04$) despite reaching 99.31 AUC. Without TGSM, $P_d$ and AUC fall by 16.42 and 7.80 points ($F_a=2.14$); spatial-only loses 14.93 $P_d$ points, and removing IRFFN drops $P_d$ by 5.40 points despite low $F_a$. Concatenation, addition, and standard FiLM also miss the full operating point, confirming that temporal guidance, bounded TSFiLM modulation, and IRFFN boundary refinement act complementarily.

Figure~\ref{fig:internal_response} diagnoses the same roles: temporal-only responses retain structured clutter, spatial-only responses isolate weak targets less cleanly, and the TSFiLM--IRFFN path concentrates target responses while reducing residual background. The visualization is representative; Table~\ref{tab:tgsm_arch_ablation} provides the controlled evidence.

\begin{table}[t]
\centering
\begingroup
\small
\begin{tabular}{lccc}
\toprule
Variant & $P_d\uparrow$ & $F_a\downarrow$ & AUC$\uparrow$ \\
\midrule
Student baseline & 92.24 & 1.05 & 94.92 \\
Logit KD & 92.85 & \underline{0.44} & 95.27 \\
Feature MSE KD & 91.58 & 1.33 & 94.54 \\
Attention KD & 92.81 & 0.74 & 95.16 \\
CWD & 91.91 & 0.49 & 96.99 \\
MGD & 92.56 & 0.66 & 97.10 \\
HeteroAKD & \underline{93.37} & 1.14 & \underline{98.25} \\
Modulation MSE & 90.58 & 0.45 & 94.08 \\
Symmetric KD & 91.42 & 3.02 & 97.98 \\
TGSMNet-S & \textbf{94.25} & \textbf{0.16} & \textbf{98.68} \\
\midrule
Exact symmetric & 91.96 & 2.33 & 97.72 \\
Directional FG + symmetric BG & \underline{93.32} & \underline{1.69} & 97.53 \\
Symmetric FG + directional BG & 89.71 & 5.72 & \underline{98.61} \\
w/o FG constraint & 89.02 & 4.31 & 98.13 \\
w/o BG constraint & 91.71 & 2.97 & 97.58 \\
\bottomrule
\end{tabular}
\endgroup
\caption{Comparison of distillation strategies (upper) and ablations of the directionality and inclusion of ATMD's foreground/background constraints (lower).}
\label{tab:distill_strategy_ablation}
\end{table}

Table~\ref{tab:distill_strategy_ablation} next asks what should be transferred. Logit and attention KD make modest operating-point improvements, whereas feature and modulation MSE do not improve target recovery and AUC together; symmetric KD reaches 97.98 AUC but produces an $F_a$ of 3.02. Among published dense-prediction methods, CWD~\cite{shu2021channel} and MGD~\cite{yang2022mgd} raise AUC from the supervised baseline's 94.92 to 96.99 and 97.10, respectively, but CWD lowers $P_d$ by 0.33 points and MGD improves it by only 0.32 points. HeteroAKD~\cite{huang2025heteroakd} is the strongest of these baselines in target recovery and threshold-swept discrimination, reaching 93.37 $P_d$ and 98.25 AUC, although its $F_a$ rises from 1.05 to 1.14. Full ATMD instead reaches $94.25$ $P_d$, $0.16$ $F_a$, and $98.68$ AUC, outperforming HeteroAKD by 0.88 $P_d$ and 0.43 AUC points while reducing $F_a$ from 1.14 to 0.16. These results favor ATMD's modulation transfer over the evaluated generic logit, feature, attention, reconstruction, and heterogeneous-architecture distillation methods.

All student variants in Table~\ref{tab:distill_strategy_ablation} select the best-mIoU checkpoint with fixed $d=0.98$. The lower block evaluates the roles of the foreground and background constraints. The matched foreground comparison shows that teacher-relative directional foreground supervision improves both $P_d$ and $F_a$ over exact matching under the same reliable-region protocol. Making only the background term directional or removing either regional constraint does not recover Full ATMD's operating point. Together, these controls are consistent with complementary foreground recovery and background restraint.

\begin{table}[t]
\centering
\begingroup
\small
\begin{tabular}{lccc}
\toprule
Setting & $P_d\uparrow$ & $F_a\downarrow$ & AUC$\uparrow$ \\
\midrule
Final only & 92.98 & 0.56 & 95.07 \\
S4 only & 93.24 & 0.89 & 95.28 \\
S8 only & 91.57 & 0.85 & 94.18 \\
S4 + S8 & 92.62 & 1.41 & 95.11 \\
Final + S4 & \underline{94.03} & 0.88 & \underline{95.96} \\
Final + S8 & 90.28 & \underline{0.50} & 93.70 \\
Full ATMD (Pred. BG only) & \textbf{94.25} & \textbf{0.16} & \textbf{98.68} \\
\midrule
Pred. FG only & 88.52 & 0.64 & 95.57 \\
Pred. FG + BG & 89.95 & 0.60 & 94.89 \\
\bottomrule
\end{tabular}
\endgroup
\caption{ATMD supervision-position (upper) and prediction-level FG/BG (lower) ablations; S4/S8 denote $\frac{1}{4}$/$\frac{1}{8}$ stages.}
\label{tab:distill_position_ablation}
\end{table}

Table~\ref{tab:distill_position_ablation} tests supervision placement and prediction-level terms. The non-monotonic partial combinations show that coordinating intermediate S4/S8 modulation with output-level control is essential, and Full ATMD is the only variant leading on all three metrics. In the lower block, with GT and S4/S8 modulation fixed, background-only prediction distillation outperforms directional foreground-only ($88.52/0.64/95.57$) and combined FG+BG ($89.95/0.60/94.89$) on all three metrics, as foreground regions are already supervised by ground-truth masks and modulation constraints.

We further verify robustness beyond single-seed IRSatVideo-LEO runs. On NUDT-MIRSDT-HiNo, ATMD lifts the student from $58.94/2.12/93.68$ ($P_d/F_a/\text{AUC}$, no KD) to $63.04/1.75/95.07$. Across seeds 42--44 on IRSatVideo-LEO, ATMD achieves $98.68/98.13/98.80$ AUC ($98.54\pm 0.36$) vs.\ $98.25/97.96/98.41$ ($98.21\pm 0.23$) for HeteroAKD, leading on every seed. Under zero-shot cross-dataset transfer, HiNo$\to$TSIRMT reaches $91.15/88.37$ (teacher/student) AUC and TSIRMT$\to$HiNo reaches $87.42/82.82$, keeping TGSMNet-S within $2.8$--$4.6$ AUC points of its teacher.

\section{Conclusion}

This work addresses the accuracy--efficiency tension in streaming MIRST detection through TGSMNet, TGSMNet-S, and ATMD. TGSMNet converts fine-grained window-level temporal evidence into bounded spatial modulation, whereas TGSMNet-S preserves the same recalibration interface through recurrent state updates. ATMD transfers the teacher's modulation behavior for target enhancement and clutter suppression via teacher-relative directional constraints instead of direct feature imitation. Across three public benchmarks, TGSMNet achieves strong target-recovery/false-alarm trade-offs, while TGSMNet-S retains competitive detection at 347.85 FPS with 0.27M parameters and 0.73 GFLOPs. Our evaluations focus on paired Mamba models for streaming MIRST; extending ATMD to broader backbones and tasks remains future work.

\section*{Acknowledgments}
This work was supported in part by the National Natural Science Foundation of China under Grant No. 12503098, in part by the Hunan Provincial Furong Plan Young Talents Program under Grant No. 2026RC3105, and in part by the Innovation Research Foundation of National University of Defense Technology under Grant No. ZK26-21. We would like to thank the anonymous reviewers for their valuable and constructive comments.

\bibliography{sample-base}

\end{document}